%% file: main.tex
\documentclass[final,1p,times]{elsarticle}

\usepackage{amssymb}
\usepackage{lipsum}
\usepackage{graphicx}  
\usepackage{booktabs}  
\usepackage{tabularx}  
\usepackage{multirow}  
\usepackage{array}     
\usepackage{threeparttable} 
\usepackage{amsmath}
\usepackage{algorithm}
\usepackage[noend]{algpseudocode}
\usepackage{algorithmicx}
\usepackage{subcaption}
\usepackage{url}
\usepackage{xcolor}
\usepackage{amsmath,amssymb,amsfonts}
\usepackage{graphicx}
\usepackage{textcomp}
\usepackage{xcolor}
\usepackage[table]{xcolor}
\usepackage{comment}
\usepackage{multirow}
\usepackage{subcaption}
\usepackage{lineno}
\PassOptionsToPackage{hyphens}{url}\usepackage{hyperref}
\usepackage{hhline}

\journal{}

\begin{document}

\begin{frontmatter}



\title{Label-Efficient Semantic Annotation of Driving Behavior}

\author[iitj]{Osho Osho \corref{cor1}}
\ead{osho.1@iitj.ac.in}

\author[iitj]{Suchetana Chakraborty}
\ead{suchetana@iitj.ac.in}


\cortext[cor1]{Corresponding author}

\address[iitj]{Department of Computer Science and Engineering, Indian Institute of Technology Jodhpur, India}
\begin{abstract}

Annotating driving behavior in naturalistic settings is critical for road safety and driver monitoring systems, yet it is constrained by the scarcity of labeled data and the cost of manual annotation. Driving data record high-frequency, multivariate sensor streams rich in behavioral information, but turning them into interpretable labels requires expert annotation that does not scale. We introduce AutoLabel, a knowledge-guided framework that annotates driving behavior directly from raw sensor data without instance-level labels; human input is limited to a predefined behavior taxonomy and a small set of expert rules, specified once. AutoLabel formulates behavior discovery as a single objective over representations, clusters, and their temporal coherence. Semantic grounding is then performed by a large language model that reasons comparatively over interpretable descriptors under the expert rules, assigning each discovered behavior a label with an agreement-based confidence. On three real-world driving datasets, AutoLabel achieves up to 97.8\% macro-F1, outperforms the closest annotation-based method by more than 20 points, and performs comparably to label-efficient methods that require labeled data. 

\end{abstract}

\begin{keyword}
Driving behavior annotation, knowledge-guided learning, unlabeled data, high-frequency time-series sensor data, representation learning, large language models
\end{keyword}

\end{frontmatter}




\input{Introduction}
\input{Related_Work}

\input{System_Design}

\input{Evaluation}
\input{Results_and_Discussion}

\input{Conclusion_and_Future_Work}


\bibliographystyle{elsarticle-num}  

\bibliography{references}






\end{document}

%% file: Introduction.tex
\section{Introduction}

Each year, road traffic crashes claim over 1.19 million lives and leave an additional 20–50 million people with non-fatal injuries \cite{who2023}. Notably, road traffic injuries are the leading cause of death among individuals aged 5–29 years \cite{who2023}. Addressing this global safety challenge requires intelligent transportation systems that rely on accurate, interpretable representations of driver behavior to support risk prediction and timely intervention. However, the development of such systems is fundamentally constrained by a persistent bottleneck: the lack of interpretable, semantically labeled behavioral data derived from real-world driving \cite{10758051}.

\begin{figure}[!t]
    \centering
    \includegraphics[width=0.55\linewidth]{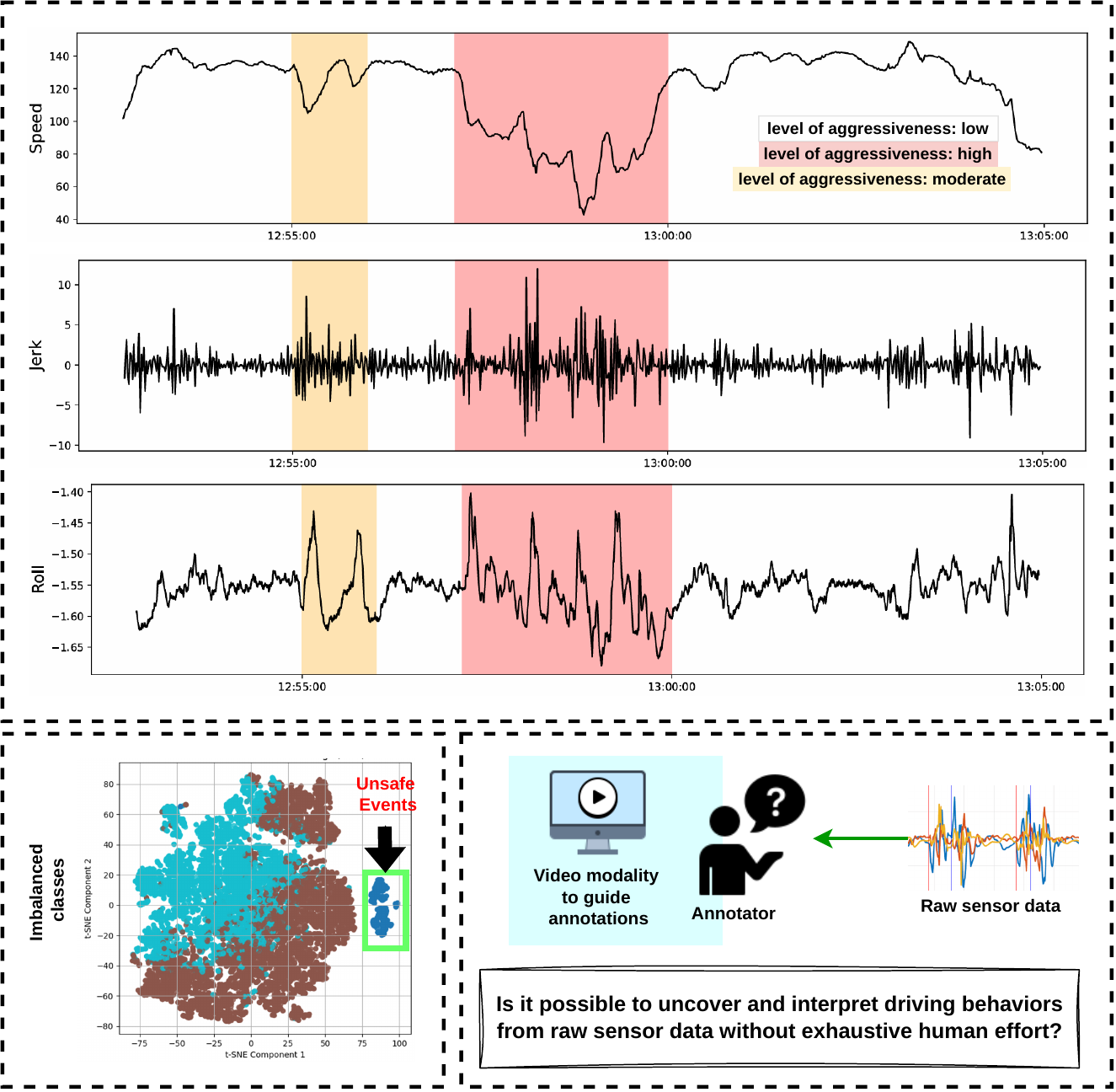}
    \caption{Annotation Challenges in Naturalistic Driving Data: (Top) Raw sensor signals show subtle, overlapping variations across behaviors, making categorization challenging. (Bottom-left) Unsafe events are rare and imbalanced, limiting the scalability and consistency of annotation. (Bottom-right) Traditional pipelines rely on manual video-sensor alignment, in which annotators visually match dashboard footage to signal segments.}
    \label{fig:first}
\end{figure}

Modern vehicles continuously generate high-frequency (10–100 Hz) multivariate time-series data from inertial measurement units (IMUs), GPS, and Controller Area Network (CAN) bus systems, capturing detailed motion dynamics such as acceleration, braking, and lane positioning \cite{10.1145/3696461}. These signals encode rich behavioral information, reflecting differences in driving style and levels of driving risk \cite{tan2024driver,3330138, xu2026invisisense}. Translating these raw sensor streams into human-interpretable behavioral semantics (e.g., aggressive, cautious, normal), however, requires expert annotation, a labor-intensive, subjective, and prohibitively expensive process at scale. As illustrated in Figure 1 (bottom-right), existing annotation workflows rely heavily on manual labeling, often supported by synchronized dashboard video to align semantic labels with sensor traces \cite{10.1145/3696461}. A single hour of driving data sampled at 50 Hz yields approximately 180,000 timesteps, rendering manual annotation infeasible for the volume of data required to support robust, data-driven safety systems \cite{feng2024atfa,3626242}.

This challenge is further exacerbated by several domain-specific factors. First, as shown in Figure 1 (top), sensor signals associated with safe, moderately aggressive, and highly aggressive driving behaviors often appear visually similar despite representing distinct behavioral intent, making reliable discrimination difficult without substantial domain expertise \cite{garcia2023new,9119813}. Second, behavioral transitions are frequently brief and subtle, such as a momentary hard brake or transient lane deviation, posing significant challenges for consistent temporal annotation even among trained experts ~\cite{9035481,zheng2011learning}. Third, safety-critical events are extremely rare in naturalistic driving data, often accounting for less than 2\% of typical driving sessions \cite{zhu2022driving,hu2021cost, osho2026pciafl}. Aggressive driving is a broader and more frequent behavior, and it has been associated with crash causation~\cite{kovaceva2020}, so annotating its levels provides an earlier and denser signal of risk than rare safety-critical events alone can. Even so, highly aggressive behavior remains a minority in the data, making the label distribution imbalanced; Figure~1 (bottom-left) illustrates this imbalance in a real-world dataset, where risky events are temporally sparse and irregular. As a result, no publicly available dataset provides reliable instance-level labels aligned with sensor data, significantly limiting progress toward scalable, data-driven transportation safety systems.

However, efforts have been made to distinguish between different driving behaviors. Early works \cite{fazeen2012safe, castignani2015driver} for this task primarily relied on rule-based heuristics, such as thresholding acceleration or braking signals (e.g., acceleration$> 3~\mathrm{m/s^2}$ suggests aggressive driving). While such approaches offer interpretability, their fixed numerical thresholds are applied to individual readings and may not transfer across vehicles, sensors, and traffic conditions, nor capture the nuanced, multidimensional nature of real-world driving behavior. More recent advances in label-efficient learning, including semi-supervised and self-supervised methods, have reduced dependence on dense annotations for time-series modeling \cite{eldele2024label,zhang2024self,li2020activitygan}. Nevertheless, these approaches still require some form of human input to assign semantic meaning to learned representations, a requirement that remains challenging for fine-grained, subjective tasks such as naturalistic driving behavior analysis. Among existing paradigms, label-efficient learning is closest to the annotation problem, as it seeks to discover behavioral structure from largely unlabeled data, yet it stops short of producing explicit semantic labels. Some recent efforts have also explored the use of large language models (LLMs) for annotation, particularly in human activity recognition (HAR) \cite{10.1145/3696461,11038734}. While promising, these methods typically assume well-defined temporal boundaries. However, this assumption rarely holds in real-world driving, where behaviors are continuous, overlapping, and context-dependent. Consequently, the core challenge of generating interpretable, temporally grounded semantic annotations from raw driving sensor data remains unresolved.

To address this challenge, we introduce AutoLabel, a knowledge-guided framework that semantically annotates driving behavior from high-frequency sensor data without instance-level annotations. AutoLabel separates what can be learned from data from what requires domain knowledge. It first discovers latent behaviors under a single objective that keeps the representations faithful to the recorded motion and coherent over time. It then grounds each behavior in a predefined taxonomy, using a large language model to apply a small set of expert rules to interpretable statistical descriptors. The rules contain no fixed numerical thresholds; they are qualitative and comparative, so each behavior is judged relative to the others in the same data. Human input is limited to the taxonomy and the rules, both specified once, and because labels are assigned per behavior rather than per instance, neither the human effort nor the number of language-model calls grows with the amount of data. Our contributions are:
\begin{enumerate}
    \item A formulation that couples representation learning, clustering, and temporal smoothing through a single objective, minimized in three sequential steps, the last solved exactly.
    \item A knowledge-guided grounding mechanism that maps discovered behaviors to a taxonomy with explicit expert rules, provides an agreement-based confidence for each label, and needs a number of language-model calls independent of the dataset size.
    \item An evaluation on three naturalistic driving datasets with instance-level annotations that we created and will release, including per-class, efficiency, and ablation analyses that isolate the contributions of the expert rules and the language model.
\end{enumerate}

\begin{figure*}
    \centering
    \includegraphics[width=1\linewidth]{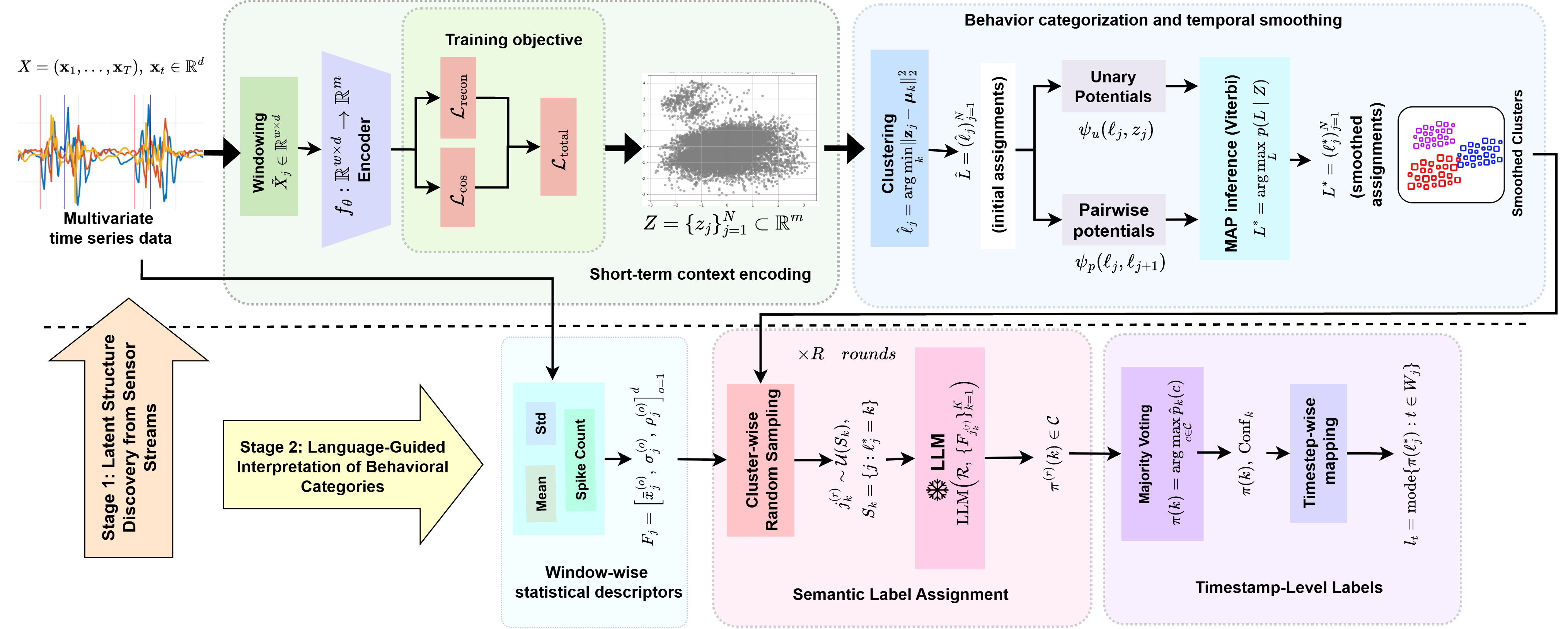}
    \caption{Overview of the proposed \textit{AutoLabel} framework. }
    \label{fig:main}
\end{figure*}

%% file: Related_Work.tex
\section{Related Work}
Traditionally, semantic knowledge of driving behavior has been acquired through manual annotation of sensor data, where human experts label behavioral events based on domain knowledge and subjective interpretation. This process is cognitively demanding, time-consuming, and difficult to scale to large volumes of driving data. To reduce reliance on manual labeling, early expert systems encoded domain knowledge using rule-based heuristics (e.g., IF acceleration $> 3~\mathrm{m/s^2}$ THEN aggressive) and fuzzy-logic controllers that mapped sensor measurements to linguistic descriptors \cite{fazeen2012safe,castignani2015driver,AXENIE2024122590}. While transparent, these approaches relied on fixed numerical thresholds applied to individual measurements, which limited their adaptability across vehicles, sensors, and driving contexts. More recent works aim to learn directly from unlabeled sensor data to minimize or avoid reliance on manual labels. These approaches leverage representation learning to extract latent behavioral structure from partially or fully unlabeled time-series data. However, their primary objective is representation learning rather than semantic annotation, and the learned embeddings typically require downstream supervision or task-specific mapping to obtain meaningful labels. Even so, they constitute the closest existing paradigm to our setting, as they operate largely without labeled data while seeking to uncover behavioral structure from raw sensor streams.

\subsection{Label-Efficient Learning for Time-Series Behavior Recognition}

To mitigate annotation costs, label-efficient learning methods aim to reduce (but not eliminate) the reliance on manually labeled data. These approaches fall into three categories: augmentation based, semi-supervised, and self-supervised learning \cite{eldele2024label,zhang2024self}. Augmentation-based methods \cite{li2020activitygan,9177281} improve robustness by generating modified versions of time-series signals through techniques such as temporal warping, cropping, or generative modeling. Semi-supervised learning approaches \cite{schmutz2022don,liu2023temporal} leverage a limited set of labeled samples alongside a larger pool of unlabeled data to guide representation learning and improve generalization. Self-supervised learning (SSL) methods seek to learn informative representations from entirely unlabeled data by solving pretext tasks defined over the input signals. Within SSL, two dominant families have emerged. Contrastive learning methods, including SimCLR-style variants \cite{meng2023mhccl,nonnenmacher2022utilizing,eldele2021time,yang2022timeclr,eldele2023self}, encourage consistency between multiple augmented views of the same sample while separating representations of different samples. Alternatively, TS2Vec-style temporal representation learners \cite{liu2024timesurl,yue2022ts2vec} capture multi-scale temporal dependencies by aligning local and global context. While these paradigms have demonstrated strong empirical performance, they often rely on auxiliary mechanisms, such as pseudo-labeling, supervised task heads, or downstream classifiers, to associate learned representations with explicit semantic meaning.


Despite their success in reducing annotation requirements, label-efficient and self-supervised methods remain insufficient for semantic behavior annotation in complex domains such as naturalistic driving. These approaches often assume access to at least sparse supervision or human intervention to associate latent representations with behavioral semantics—an assumption that does not scale for fine-grained, subjective, and context-dependent driving behaviors. Moreover, although self-supervised methods are effective at uncovering latent structure in time-series data, the resulting representations are typically difficult to interpret without additional labeling or task-specific supervision. In the context of driving behavior analysis, representation learning therefore serves not as an endpoint, but as an intermediate mechanism for discovering latent behavioral structure and segmenting fine-grained patterns from high-frequency sensor streams.

\subsection{Large Language Models for Reducing Labeling Effort}

More recently, large language models (LLMs) have been widely applied to time-series analysis~\cite{depaiva2026leveraging} and explored as a means to further reduce labeling effort. Chen et al. \cite{chen2025large} address few-shot multivariate time-series classification by aligning sensor sequences with LLM token spaces using a patch-wise temporal convolutional encoder and adapting a pretrained decoder via LoRA. While effective under limited supervision, this approach assumes relatively consistent temporal patterns and clearly separable class semantics. SensorGPT \cite{11038734} eliminates the need for real-world labeling by synthesizing sensor data from textual descriptions via a multi-stage pipeline comprising activity generation, sensor signal mapping, and unsupervised domain adaptation, achieving strong results in human activity recognition (HAR). However, this method relies on deterministic text-to-signal mappings that are difficult to define for nuanced, context-dependent driving behaviors.

Closer to direct semantic annotation, the contrastive-based ConAnnotate framework \cite{10.1145/3696461} embeds raw sensor signals using contrastive learning and employs an LLM to infer labels by comparing query embeddings against a small set of prototypes. While promising, such approaches typically assume a predefined class vocabulary, a clear intra-class structure, and well-defined temporal boundaries. These assumptions often break down in real-world driving, where behaviors transition fluidly, overlap temporally, and may lack precise linguistic definitions. As a result, existing LLM-based methods do not explicitly address temporally diffuse, overlapping, or ambiguous behavioral transitions, which are defining characteristics of naturalistic driving data and pose a central challenge for autonomous semantic knowledge acquisition in expert systems.

%% file: System_Design.tex
\section{Proposed Framework: AutoLabel}

\subsection{Problem Definition}
\label{sec:problem}

Let $X = (x_1, \ldots, x_T)$, where $x_t \in \mathbb{R}^d$, denote a driving recording comprising $d$ sensor channels sampled at a fixed rate. Let $\mathcal{C}$ be a predefined taxonomy containing $K = |\mathcal{C}|$ behavior categories. In this work, $\mathcal{C} = \{\texttt{low}, \texttt{moderate}, \texttt{high}\}$ represents three levels of driving aggressiveness. Our objective is to learn a mapping
$\phi : \mathbb{R}^{T \times d} \rightarrow \mathcal{C}^{T}$
that assigns a label $l_t \in \mathcal{C}$ to each time step. Each assignment considers the temporal context surrounding $t$, rather than an isolated sensor reading. No labeled instances are available; supervision is limited to the predefined taxonomy $\mathcal{C}$ and a small set of expert rules $\mathcal{R}$ that relate measurable motion characteristics to the corresponding categories (Section~\ref{sec:mapping}). A dataset consists of several recordings; for clarity, we describe the method for a single recording. The model, the clusters, and the semantic labels are shared across all recordings, whereas windows and temporal smoothing never cross recording boundaries.

AutoLabel computes $\phi$ through two stages (Figure~2). Stage~1 groups short windows of $X$ into latent clusters that capture patterns in the recorded motion while accounting for their temporal continuity. Stage~2 assigns each cluster a semantic category from $\mathcal{C}$ using the expert rules $\mathcal{R}$ and propagates the resulting category to the corresponding time steps. Accordingly, the framework distinguishes three types of labels: \emph{latent cluster assignments} $\ell_j \in \{1, \ldots, K\}$ for windows (Stage~1), \emph{semantic cluster labels} $\pi(k) \in \mathcal{C}$ for clusters (Stage~2), and \emph{timestamp-level labels} $l_t \in \mathcal{C}$, which constitute the final output. Algorithm~\ref{alg:autolabel} summarizes the complete procedure.

\subsection{Stage 1: Latent Structure Discovery from Sensor Streams}
\label{sec:stage1}

Stage~1 embeds each window, clusters the resulting representations, and smooths the cluster assignments over time. These steps are formulated through a common objective over the encoder and decoder parameters $(\theta,\eta)$, the centroids $M=\{\mu_k\}_{k=1}^{K}$, and the
assignment sequence $L=(\ell_1,\ldots,\ell_N)$:
\begin{equation}
\label{eq:objective}
\mathcal{J}(\theta,\eta,M,L) =
\alpha \mathcal{L}_{\mathrm{recon}}(\theta,\eta)
+ \beta \mathcal{L}_{\mathrm{cos}}(\theta)
+ \sum_{j=1}^{N} \bigl\|z_j-\mu_{\ell_j}\bigr\|_2^2
+ \lambda \sum_{j=1}^{N-1}
\mathbb{I}\bigl(\ell_j\neq\ell_{j+1}\bigr),
\end{equation}
where $z_j=f_\theta(\tilde{X}_j)$ denotes the embedding of window $j$. The four terms, respectively, capture reconstruction fidelity, coherence between adjacent embeddings, the distance of each embedding from its assigned centroid, and the cost of changes in cluster membership between consecutive windows.

We minimize $\mathcal{J}$ through three sequential optimization steps. (i)~The encoder and decoder minimize the first two terms over $(\theta,\eta)$ (Section~\ref{sec:encoding}). (ii)~With the embeddings $Z=\{z_j\}_{j=1}^{N}$ fixed, clustering minimizes the third term over $M$ and the initial assignments $\hat{L}$ (Section~\ref{sec:clustering}). (iii)~With $Z$ and $M$ fixed, smoothing minimizes the last two terms over $L$ (Section~\ref{sec:smoothing}). Since $Z$ remains fixed after step~(i), the weight of the clustering term relative to the first two terms does not affect the solution, and its weight relative to $\lambda$ can be absorbed into $\lambda$; we therefore set it to one. Step~(iii) is solved exactly and cannot increase $\mathcal{J}$ relative to the initial assignments $\hat{L}$. However, the overall procedure does not guarantee a joint minimum.

Prior formulations combine clustering with temporal-switching penalties~\cite{ticc} or with learned representations~\cite{dec,lee2024deep}. AutoLabel enforces temporal coherence at both the representation level, through the cosine loss, and the assignment level, through the transition penalty, while linking the resulting clusters to explicit domain knowledge.

\subsubsection{Short-Term Context Encoding}
\label{sec:encoding}
We segment $X$ into $N$ overlapping windows of length $w$ and stride $s < w$. Window $j$ covers the time steps $W_j$ and contains the readings $\tilde{X}_j \in \mathbb{R}^{w \times d}$. The encoder $f_\theta : \mathbb{R}^{w \times d} \rightarrow \mathbb{R}^{m}$ must capture both the relations between channels and their evolution within a window. It therefore combines convolutional layers, which extract short local patterns across channels, with a bidirectional LSTM, which models temporal dependencies in both directions (CNN--BiLSTM). A decoder $g_\eta$ maps each embedding back to the input space, giving the reconstruction loss
\begin{equation}
\mathcal{L}_{\mathrm{recon}} = \sum_{j=1}^{N} \bigl\| \tilde{X}_j - g_\eta(z_j) \bigr\|_F^2 .
\end{equation}
Adjacent windows share at least $w - s$ time steps and are therefore likely to reflect similar behavior. We encode this assumption of temporal continuity with a cosine loss over the adjacent pairs $\mathcal{P} = \{(j, j+1)\}_{j=1}^{N-1}$:
\begin{equation}
\mathcal{L}_{\mathrm{cos}} = \sum_{(i, j) \in \mathcal{P}} \bigl( 1 - \cos(z_i, z_j) \bigr).
\end{equation}
This loss is a soft constraint on the \emph{directions} of the embeddings and does not force adjacent windows to share a behavior. The two losses are complementary: the cosine loss alone is minimized by mapping all windows to a single direction, whereas the reconstruction loss requires each embedding to retain the information needed to recover its corresponding window, thereby reflecting motion changes. The encoder and decoder are trained jointly on
\begin{equation}
\mathcal{L}_{\mathrm{total}} = \alpha \mathcal{L}_{\mathrm{recon}} + \beta \mathcal{L}_{\mathrm{cos}},
\qquad \alpha, \beta > 0 .
\end{equation}

\subsubsection{Behavior Categorization via Latent Clustering}
\label{sec:clustering}
After training, we $\ell_2$-normalize the embeddings, so that the squared Euclidean distance $\| z_i - z_j \|_2^2 = 2 - 2\cos(z_i, z_j)$ agrees with the similarity encouraged by $\mathcal{L}_{\mathrm{cos}}$. Since the encoder is no longer updated, this affects only the last two terms of Eq.~\eqref{eq:objective}, in which $z_j$ hereafter denotes the normalized embedding. With $Z$ fixed, minimizing the third term of Eq.~\eqref{eq:objective} over $M$ and the assignments is the $K$-Means objective. We solve it with Lloyd's algorithm, initialized by $k$-means++, which converges to a local optimum and yields the centroids $\{\mu_k\}_{k=1}^{K}$ and the initial assignments
\begin{equation}
\hat{\ell}_j = \arg\min_{k \in \{1, \ldots, K\}} \bigl\| z_j - \mu_k \bigr\|_2^2,
\qquad j = 1, \ldots, N .
\end{equation}
Matching the number of clusters to the size of the taxonomy is a design choice. The clusters carry no semantics at this point and are related to the categories only in Stage~2. Thus, the taxonomy fixes the number of clusters and the label vocabulary, whereas the embeddings, assignments, and temporal segmentation are learned without behavioral labels.

\subsubsection{Temporal Smoothing of Behavioral Clusters}
\label{sec:smoothing}
Since each window is assigned independently, $\hat{L}$ may contain spurious changes caused by boundary effects or short-term noise. We therefore infer the assignment sequence jointly with a linear-chain conditional random field (CRF)~\cite{lafferty2001,forney1973} conditioned on the embeddings,
\begin{equation}
p(L \mid Z) \propto
\exp\Biggl( \sum_{j=1}^{N} \psi_u(\ell_j, z_j) + \sum_{j=1}^{N-1} \psi_p(\ell_j, \ell_{j+1}) \Biggr),
\end{equation}
whose unary potential favors the nearest centroid and whose Potts pairwise potential
penalizes changes of cluster:
\begin{equation}
\psi_u(\ell_j, z_j) = -\bigl\| z_j - \mu_{\ell_j} \bigr\|_2^2,
\qquad
\psi_p(\ell_j, \ell_{j+1}) =
\begin{cases}
0, & \ell_j = \ell_{j+1}, \\
-\lambda, & \ell_j \neq \ell_{j+1},
\end{cases}
\qquad \lambda > 0 .
\end{equation}
Because $-\log p(L \mid Z)$ equals the last two terms of Eq.~\eqref{eq:objective} up to
an additive constant, the maximum a posteriori sequence
\begin{equation}
L^{*} = (\ell_1^{*}, \ldots, \ell_N^{*}) = \arg\max_{L} \, p(L \mid Z)
\end{equation}
is exactly step~(iii) of the optimization. We compute it with the Viterbi algorithm in
$O(NK^2)$ time.

The penalty has a direct interpretation: a sustained change of cluster incurs $\lambda$ once, whereas a single window that departs from the cluster of both its neighbors incurs it twice and is kept only if its embedding favors the departure by more than $2\lambda$. We set $\lambda$ once, before smoothing, from the fixed embeddings and the $K$-Means solution $(\{\mu_k\}, \hat{L})$:
\begin{equation}
\label{eq:lambda}
\lambda = \frac{1}{N} \sum_{j=1}^{N} \bigl\| z_j - \mu_{\hat{\ell}_j} \bigr\|_2^2 ,
\end{equation}
i.e., the mean within-cluster squared distance, which scales $\lambda$ to the
embedding space. No behavioral labels are involved.

\subsection{Stage 2: Language-Guided Interpretation of Behavioral Categories}
\label{sec:stage2}
The clusters from Stage~1 are coherent but carry no semantics. Because embeddings are not interpretable by rules or by a language model, Stage~2 returns to the sensor channels, summarizes each window with interpretable statistics, and infers the category of each cluster by applying the rules $\mathcal{R}$ to these statistics with an LLM.

\begin{algorithm}[t]
\caption{AutoLabel}
\label{alg:autolabel}
\resizebox{0.8\columnwidth}{!}{%
\begin{minipage}{\columnwidth}
\begin{algorithmic}[1]
\Require Recordings of a dataset, each $X \in \mathbb{R}^{T \times d}$; taxonomy $\mathcal{C}$ with
$K = |\mathcal{C}|$; rules $\mathcal{R}$ (prompt); window $w$, stride $s$; weights
$\alpha, \beta$; threshold factor $\gamma$; number of valid rounds $R$
\Ensure Timestamp-level labels $l_t$ for every recording
\Statex \textit{Stage 1: latent structure discovery}
\State Segment each recording into windows; collect $\{\tilde{X}_j\}_{j=1}^{N}$
\State Train $(f_\theta, g_\eta)$ on $\alpha \mathcal{L}_{\mathrm{recon}} + \beta \mathcal{L}_{\mathrm{cos}}$; \; $z_j \gets f_\theta(\tilde{X}_j)$
\State $\{\mu_k\}_{k=1}^{K}, \hat{L} \gets$ K-Means$(Z, K)$
\State Compute $\lambda$ by Eq.~\eqref{eq:lambda}; \; $L^{*} \gets$ Viterbi$(Z, \{\mu_k\}, \lambda)$ per recording
\Statex \textit{Stage 2: knowledge-guided interpretation}
\State Compute $\delta_o$ by Eq.~\eqref{eq:delta} and descriptors $F_j$ for all windows
\State $r \gets 0$
\While{$r < R$}
  \State Draw $j_k$ uniformly from $S_k = \{ j : \ell_j^{*} = k \}$ for each non-empty $S_k$
  \State Query $\mathrm{LLM}(\mathcal{R}, \{F_{j_k}\}_k)$
  \If{the response is valid}
    \State $r \gets r + 1$; \; store $(\pi^{(r)}(k))_k$
  \EndIf
\EndWhile
\State $\pi(k) \gets \arg\max_{c} \hat{p}_k(c)$; \; $\mathrm{Conf}_k \gets \hat{p}_k(\pi(k))$
\State $l_t \gets \operatorname{mode}\{ \pi(\ell_j^{*}) : t \in W_j \}$ for every time step of every recording
\end{algorithmic}
\end{minipage}%
}
\end{algorithm}

\begin{figure}
    \centering
    \includegraphics[width=0.90\linewidth]{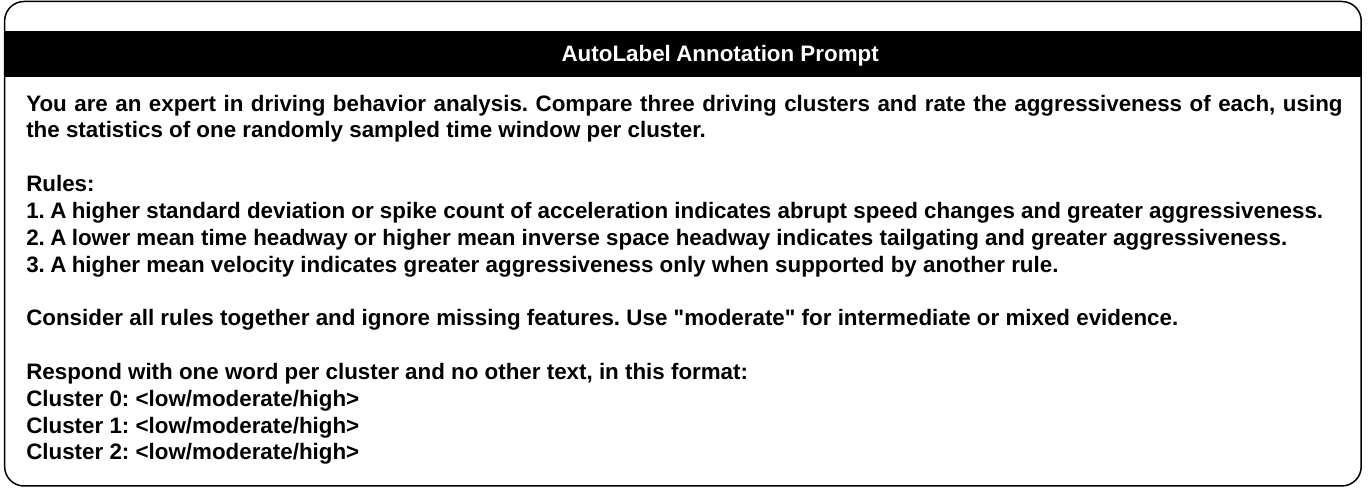}
    \caption{The AutoLabel annotation prompt is provided to LLMs to assist semantic interpretation of driving behaviors.}
    \label{fig:placeholder}
\end{figure}

\subsubsection{Statistical Encoding of Latent Segments}
\label{sec:descriptors}
We use velocity, longitudinal acceleration, time headway, and inverse space headway, where available (Table~\ref{tab:channels}). Statistics are computed in physical (SI) units, before standardization. For each channel $o$, let $V^{(o)} \subseteq \{1, \ldots, T\}$ denote the time steps with a valid reading, and let $V_j^{(o)} = V^{(o)} \cap W_j$. All readings are valid except headway readings without a preceding vehicle, for which headway is undefined. Over $V_j^{(o)}$, we compute the mean $\bar{x}_j^{(o)}$, the standard deviation $\sigma_j^{(o)}$, and the
spike count,
\begin{equation}
\rho_j^{(o)} = \sum_{t \,:\, t,\, t-1 \,\in\, V_j^{(o)}}
\mathbb{I}\Bigl( \bigl| x_t^{(o)} - x_{t-1}^{(o)} \bigr| > \delta_o \Bigr),
\end{equation}
which measure the level, the variability, and the abruptness of the signal, respectively. The spike count is necessary because the mean and the standard deviation are invariant to the order of the readings and thus cannot separate a gradual change from a sudden one. On the acceleration channel, it counts large jerk events, which have been studied as an indicator of aggressive driving~\cite{kovaceva2020}. The threshold $\delta_o$ is a
multiple of the standard deviation of the differences between consecutive valid
readings, pooled over all unlabeled recordings of the dataset:
\begin{equation}
\label{eq:delta}
\delta_o = \gamma \cdot \operatorname{SD}\bigl\{ x_t^{(o)} - x_{t-1}^{(o)} :
t,\, t-1 \in V^{(o)} \bigr\}, \qquad \gamma > 0 .
\end{equation}
The descriptor of window $j$ is
\begin{equation}
F_j = \bigl[ \bar{x}_j^{(1)}, \ldots, \bar{x}_j^{(d)},\;
\sigma_j^{(1)}, \ldots, \sigma_j^{(d)},\;
\rho_j^{(1)}, \ldots, \rho_j^{(d)} \bigr] .
\end{equation}
If $V_j^{(o)}$ is empty, the three entries of channel $o$ are marked as unavailable and are omitted from the prompt.

\subsubsection{Mapping Latent Behavior Categories to Semantic Labels}
\label{sec:mapping}
The \texttt{AutoLabel Annotation Prompt} (Figure~3) states the
rules $\mathcal{R}$ in natural language. Following prior findings that link aggressive
driving to large jerk events~\cite{kovaceva2020}, short following
headway~\cite{song2010,kovaceva2020}, and vehicle kinematics~\cite{kamrani2018}, the
rules are:
(1)~a higher standard deviation or spike count of acceleration indicates abrupt speed
changes;
(2)~a lower mean time headway or a higher mean inverse space headway indicates close
following; and
(3)~a higher mean velocity indicates greater aggressiveness only when supported by rule~(1) or~(2).
The rules are qualitative, contain no numerical thresholds, and are specified once for
the taxonomy rather than for individual instances. A rule is not applied when the
descriptors it refers to are unavailable.

Let $S_k = \{ j : \ell_j^{*} = k \}$ denote the windows
of cluster $k$ after smoothing. Clusters with $S_k = \emptyset$ label no window and
are omitted. In round $r$, we draw one window $j_k^{(r)}$ uniformly at random from each
$S_k$, independently across rounds, and query the LLM with the prompt and the
descriptors of all clusters:
\begin{equation}
\bigl( \pi^{(r)}(1), \ldots, \pi^{(r)}(K) \bigr) =
\mathrm{LLM}\Bigl( \texttt{AutoLabel Prompt},\;
\bigl\{ F_{j_1^{(r)}}, \ldots, F_{j_K^{(r)}} \bigr\} \Bigr),
\end{equation}
where $\pi^{(r)}(k) \in \mathcal{C}$ is the label of cluster $k$ in round $r$. All
clusters appear in the same query because the rules are comparative: each cluster is
judged relative to the others. A round is \emph{valid} if the response assigns a
category in $\mathcal{C}$ to every cluster in the required format. Invalid responses are
discarded and redrawn until $R$ valid rounds are collected. Each cluster receives its most frequent label across rounds,
\begin{equation}
\pi(k) = \arg\max_{c \in \mathcal{C}} \; \hat{p}_k(c),
\qquad
\hat{p}_k(c) = \frac{1}{R} \sum_{r=1}^{R} \mathbb{I}\bigl( \pi^{(r)}(k) = c \bigr),
\end{equation}
where ties are broken by collecting further valid rounds until one label leads, with
$R$ then denoting the final number of valid rounds. The mapping $\pi$ need not be one-to-one; if two clusters receive the same label, the remaining category is not predicted for that dataset. We define the confidence of cluster
$k$ as $\mathrm{Conf}_k = \hat{p}_k\bigl(\pi(k)\bigr)$. Since rounds are independent,
$\hat{p}_k(c)$ estimates the probability that cluster $k$ receives label $c$ when one
window is drawn at random from every cluster, with a standard error of at most
$1/(2\sqrt{R})$. $\mathrm{Conf}_k$ therefore measures how consistently the windows of a
cluster support its label. It is neither the predictive probability of the LLM nor an
estimate of accuracy: repeated sampling reduces the dependence on individual windows but
does not establish that the label is correct, which we evaluate in Section~4. Each window inherits the label of its cluster, and each time step receives the majority label of the windows that contain it:
\begin{equation}
l_t = \operatorname{mode}\bigl\{ \pi(\ell_j^{*}) : t \in W_j \bigr\}.
\label{eq:propagation}
\end{equation}
Ties are broken in favor of the window whose center is closest to $t$, and then in favor of the earlier window. This step assumes that the windows of a cluster share a similar level of aggressiveness, and $\mathrm{Conf}_k$ indicates how well the data support this assumption. Algorithm~\ref{alg:autolabel} lists the complete procedure.

%% file: Evaluation.tex
\section{Evaluation}

\subsection{Datasets}
\label{sec:datasets}

We evaluate AutoLabel on two public benchmarks and one in-house dataset, summarized in Tables~\ref{tab:datasets} and~\ref{tab:channels}.

\begin{itemize}
    \item \textbf{NGSIM US-101}~\cite{ngsim_dataset} provides vehicle trajectories recorded at 10~Hz over a 640-m section of southbound US Highway~101 in Los Angeles, covering five mainline lanes. The available measurements include velocity, acceleration, space headway, and time headway. We randomly select 2,000 vehicle trajectories for evaluation.

    \item \textbf{UAH-DriveSet}~\cite{7795584} contains over 500 minutes of smartphone sensor recordings from six drivers and six vehicles, covering normal, drowsy, and aggressive driving on motorways and secondary roads. We use all 40 trips and refine the original trip-level annotations into instance-level aggressiveness labels.

    \item \textbf{In-house dataset} comprises 10 trips of approximately 1.5~hours each, recorded by 10 drivers on urban and highway roads with smartphone IMU and GPS sensors and synchronized forward-facing video. The smartphones were mounted with the screen facing upward and the $y$-axis aligned with the vehicle's forward direction. All participants gave informed consent, and the data collection was approved by the Institutional Ethics Committee.
\end{itemize}

A recording is one vehicle trajectory in NGSIM US-101 and one trip in UAH-DriveSet and the in-house dataset.

\paragraph{Input channels}
All datasets use velocity, longitudinal acceleration, time headway, and inverse space headway, expressed in SI units (Table~\ref{tab:channels}). NGSIM US-101 provides all four channels directly. For UAH-DriveSet, longitudinal acceleration is taken from the Kalman-filtered accelerometer axis aligned with the direction of travel and converted from $g$ to m/s$^2$, and velocity from the GPS speed. Time headway and inverse space headway are derived from the dataset's vehicle-detection output, which reports the camera-based distance to the vehicle ahead and the corresponding time headway (distance divided by own speed); inverse space headway is the reciprocal of this distance. For the in-house dataset, longitudinal acceleration corresponds to the accelerometer $y$-axis, and velocity corresponds to GPS speed. Because the in-house sensors do not measure the vehicle ahead, we estimate its distance $D$ from the synchronized video: a vehicle detector (YOLOv8~\cite{yolov8}) locates vehicles in each frame, the nearest one in the ego lane is selected, and $D = f\,W/w$ is obtained from the camera focal length $f$ (in pixels), a typical vehicle width $W$ (1.8~m for cars, 2.5~m for buses and trucks), and the width $w$ of its bounding box (in pixels). Time headway and inverse space headway are then $D/v$ and $1/D$, where $v$ is the GPS speed. Estimates outside 2--60~m are discarded and the remaining values are smoothed with a centered five-sample median. Applied to the UAH-DriveSet videos, this procedure yields a median relative error of 13.28\% for the distances provided by the dataset. In all datasets, headway is treated as missing when no vehicle ahead is detected (Section~\ref{sec:descriptors}).

\paragraph{Sampling rates}
All channels are brought to a common rate of 10~Hz. NGSIM US-101 is already sampled at 10~Hz. In UAH-DriveSet, the accelerometer data are recorded at 10~Hz, and the GPS speed at 1~Hz; the GPS speed and the vehicle-detection output are linearly interpolated onto the 10-Hz accelerometer time grid. In the in-house dataset, the 20-Hz IMU signal is low-pass filtered and downsampled by a factor of two; the GPS speed, recorded at 1~Hz, is linearly interpolated to 10~Hz, and the video-based distance is computed at 10~Hz. Headway values are not interpolated across gaps in which no vehicle ahead is detected. As a result, a 50-sample window spans 5~s in every dataset.

\begin{table}[ht]
\centering
\caption{Dataset statistics. Class shares are calculated from the timestamp-level ground truth.}
\label{tab:datasets}
\resizebox{\columnwidth}{!}{%
\begin{tabular}{@{}lccc@{}}
\hline
 & NGSIM US-101 & UAH-DriveSet & In-house \\
\hline
Recordings & 2,000 vehicles & 40 trips & 10 trips \\
Total duration (h) & $\approx$30.8 & $>$8.33 & 15 \\
\texttt{low} / \texttt{moderate} / \texttt{high} (\%)
& 47.24 / 47.41 / 5.35
& 39.27 / 36.93 / 23.80
& 49.56 / 39.84 / 10.60 \\
Fleiss' $\kappa$ & 0.77 & 0.82 & 0.79 \\
\hline
\end{tabular}%
}
\end{table}

\begin{table}[ht]
\centering
\caption{Input channels and sampling rates. ``Derived'' marks channels computed from the dataset's camera-based distance to the vehicle ahead (UAH-DriveSet) or from our video-based estimate (in-house).}
\label{tab:channels}
\resizebox{0.8\columnwidth}{!}{%
\begin{tabular}{@{}lccc@{}}
\hline
 & NGSIM US-101 & UAH-DriveSet & In-house \\
\hline
Velocity (m/s) & \checkmark & GPS & GPS \\
Longitudinal acceleration (m/s$^2$) & \checkmark & IMU & IMU \\
Time headway (s) & \checkmark & Derived & Derived (video) \\
Inverse space headway (1/m) & \checkmark & Derived & Derived (video) \\
\hline
Number of channels ($d$) & 4 & 4 & 4 \\
Original sampling rate & 10~Hz & 10~Hz (IMU), 1~Hz (GPS) & 20~Hz (IMU), 1~Hz (GPS) \\
Sampling rate used & 10~Hz & 10~Hz & 10~Hz \\
\hline
\end{tabular}%
}
\end{table}

The share of highly aggressive behavior (5.35--23.80\%) exceeds the rate of safety-critical events reported in the literature, as expected for a broader behavioral category, but it is the smallest class in all three datasets. We therefore report per-class results in addition to overall metrics.

\paragraph{Annotation}
We manually annotated all three datasets using synchronized video to obtain instance-level aggressiveness labels aligned with vehicle dynamics, which the original annotations do not provide. Each data timestamp was assigned one of three levels, \texttt{low}, \texttt{moderate}, or \texttt{high}, following prior work on driving behavior and risk assessment~\cite{7795584,9705507}. Three independent annotators, each with at least three years of driving experience, labeled the data, and the final labels were determined by majority voting. Inter-annotator agreement, measured by Fleiss' $\kappa$, was 0.77, 0.82, and 0.79 for NGSIM US-101, UAH-DriveSet, and the in-house dataset, respectively, indicating substantial to almost perfect agreement~\cite{landis1977}.

The annotation protocol was independent of AutoLabel. Annotators judged only observable driving maneuvers and traffic interactions in the videos, including lane changes, following distance, overtaking, and braking intensity. They had no access to sensor measurements, numerical thresholds, or sensor-to-label mapping rules, including the Stage~2 descriptors (mean, standard deviation, and spike count) and the prompt. Although the in-house headway is estimated from the same videos, it is computed automatically and was never shown to the annotators. This separation limits potential circularity between the ground-truth labels and the knowledge base used for semantic grounding.

\subsection{Experimental Setup}
\label{sec:setup}
All experiments run on a single NVIDIA RTX A5000 GPU (24~GB).\footnote{Code and annotations will be made publicly available upon acceptance.} Each recording is segmented into windows of $w = 50$ samples with stride $s = 10$, i.e., 5~s and 1~s at 10~Hz, and the last window of each recording is aligned with its end so that every time step is covered. Encoder inputs are standardized per channel over all recordings of a dataset, whereas the descriptors are computed on the original SI values.

\textit{Stage~1.} The encoder applies two one-dimensional convolutional layers (64 filters, kernel size 5, ReLU), followed by dropout (0.2) and a single-layer bidirectional LSTM with 64 hidden units per direction; the concatenated final hidden states are projected to the 64-dimensional embedding by a linear layer. The decoder repeats the embedding over the 50 time steps, passes it through a single-layer LSTM with 128 hidden units, and maps each output to the 4 channels with a linear layer. The encoder and decoder are trained for 100 epochs with Adam (learning rate $10^{-3}$, batch size 128) on $\mathcal{L}_{\mathrm{total}}$, with the mean squared error as the reconstruction loss, $\alpha = 1$, and $\beta = 0.3$. The embeddings are $\ell_2$-normalized and clustered into $K = 3$ clusters with $K$-Means, using $k$-means++ initialization and 10 restarts. The assignment sequence for each recording is then smoothed using Viterbi decoding, with $\lambda$ computed via Eq.~\eqref{eq:lambda}.

\textit{Stage~2.} Spike thresholds follow Eq.~\eqref{eq:delta} with $\gamma = 3$, so a change between consecutive readings counts as a spike when it exceeds three standard deviations of the typical change. The three descriptors were retained after screening candidate statistics for redundancy with Spearman correlation, without labels, keeping the most interpretable statistic from each highly correlated group (Supplementary Table~S1). For semantic interpretation, we run Llama~3.2 (3B parameters, the default \texttt{llama3.2} model in Ollama, 4-bit quantized) locally via the Ollama API at a temperature of 0 (greedy decoding). The responses are therefore nearly deterministic, and the main source of randomness in Stage~2 is the sampling of windows. We collect $R = 200$ valid rounds per dataset, each with one randomly sampled window per cluster.

\paragraph{Evaluation Protocol}
\label{sec:protocol}
Each dataset is split into 70\% training and 30\% test recordings (1{,}400/600 NGSIM vehicles, 28/12 UAH trips, 7/3 in-house trips), so no recording appears in both sets, and all metrics are computed on the test recordings. AutoLabel uses no labels; its Stage~1, like the encoders of the representation-learning baselines, is fitted on the unlabeled windows of all recordings. TS-TFC~\cite{liu2023temporal}, TimesURL~\cite{liu2024timesurl}, MHCCL~\cite{meng2023mhccl}, and TS2Vec~\cite{yue2022ts2vec} use their official implementations: after representation learning, a logistic-regression classifier is trained on the embeddings of 10\% of the labeled training windows, and its window-level predictions are propagated to time steps with Eq.~\eqref{eq:propagation}. ConAnnotate~\cite{10.1145/3696461} builds its class prototypes from the same 10\% of labeled windows. We report timestamp-level accuracy, macro-F1, and per-class F1, as the mean $\pm$ standard deviation over five runs with different random seeds. Ground-truth labels are used only for evaluation: all settings of Section~\ref{sec:setup}, including $\beta$, were fixed before evaluation and not tuned on them. 

%% file: Results_and_Discussion.tex
\section{Results}

\subsection{Comparison with Label-Efficient and Annotation-Based Methods}
\label{sec:main}

Table~\ref{tab:baseline_comparison} compares \textit{AutoLabel} with label-efficient representation-learning and annotation-based methods on the three datasets. Despite using no instance-level annotations, \textit{AutoLabel} achieves the best overall performance on NGSIM US-101, with an accuracy of 96.09\% and a macro-F1 of 96.15\%. On UAH-DriveSet, \textit{AutoLabel} achieves the highest macro-F1 (97.76\%), while TimesURL achieves a marginally higher accuracy (98.10\% versus 97.48\%). On the in-house dataset, TimesURL leads on both metrics, by less than one percentage point. Notably, \textit{AutoLabel} obtains these results without the 10\% of labeled training windows provided to the label-efficient baselines. The comparison with the annotation-based method further highlights the effectiveness of the proposed approach: \textit{AutoLabel} improves macro-F1 over ConAnnotate by 21.74, 21.44, and 21.05 percentage points on NGSIM US-101, UAH-DriveSet, and the in-house dataset, respectively. This consistent improvement suggests that learning behavior categories from temporal structure is a more effective strategy for driving data than the contrastive representation learning used by ConAnnotate. The reconstruction term in \textit{AutoLabel} preserves the temporal characteristics of each window, while the cosine term encourages coherent representations across adjacent windows; both properties suit driving data, where behaviors change gradually rather than at clearly separated boundaries. Taken together, the results show that \textit{AutoLabel} generates reliable semantic annotations without manually labeled training instances, while performing comparably to methods that rely on labeled data.

\paragraph{Class-wise Results}

Table~\ref{tab:classwise} reports the per-class F1-scores across the three datasets. \textit{AutoLabel} achieves the highest F1-score across all three classes on NGSIM US-101 and on the \texttt{moderate} and \texttt{high} classes of UAH-DriveSet, while matching TimesURL on \texttt{low}. On the in-house dataset, TimesURL achieves the highest F1-score across all classes, with \textit{AutoLabel} remaining competitive, recording 96.03\%, 97.77\%, and 98.04\% for \texttt{low}, \texttt{moderate}, and \texttt{high}, respectively. Across datasets, \textit{AutoLabel} maintains F1-scores above 94\% for every class, indicating consistent performance across different levels of aggressiveness. In contrast, ConAnnotate exhibits substantially lower performance across all classes and datasets. The results further show that \textit{AutoLabel} maintains strong performance on the \texttt{high} class, despite its relatively lower representation in the data. Overall, the class-wise results demonstrate \textit{AutoLabel} 's ability to consistently distinguish aggressiveness levels across datasets.

\begin{table}[t]
\centering
\caption{Timestamp-level accuracy and macro-F1 (\%, mean $\pm$ std over five seeds) on the test recordings. Baselines use 10\% of the labeled training windows; \textit{AutoLabel} uses none. Best result per column in bold.}
\label{tab:baseline_comparison}
\resizebox{\textwidth}{!}{%
\begin{tabular}{@{}llcccccc@{}}
\hline
\textbf{Method} & \textbf{Type} & \multicolumn{2}{c}{\textbf{NGSIM US-101}} & \multicolumn{2}{c}{\textbf{UAH-DriveSet}} & \multicolumn{2}{c}{\textbf{In-house}} \\
 & & Accuracy & Macro-F1 & Accuracy & Macro-F1 & Accuracy & Macro-F1 \\
\hline
TS-TFC~\cite{liu2023temporal} & Label-efficient & 79.97$\pm$0.82 & 79.41$\pm$0.91 & 95.81$\pm$0.34 & 95.75$\pm$0.41 & 94.85$\pm$0.52 & 94.46$\pm$0.63 \\
TimesURL~\cite{liu2024timesurl} & Label-efficient & 95.68$\pm$0.41 & 95.62$\pm$0.38 & \textbf{98.10$\pm$0.21} & 97.58$\pm$0.29 & \textbf{98.20$\pm$0.19} & \textbf{98.20$\pm$0.23} \\
TS2Vec~\cite{yue2022ts2vec} & Label-efficient & 94.38$\pm$0.56 & 94.58$\pm$0.49 & 96.21$\pm$0.44 & 96.30$\pm$0.38 & 97.31$\pm$0.33 & 97.01$\pm$0.41 \\
MHCCL~\cite{meng2023mhccl} & Label-efficient & 92.58$\pm$0.73 & 93.89$\pm$0.58 & 87.51$\pm$0.95 & 88.13$\pm$0.87 & 89.21$\pm$1.12 & 87.99$\pm$1.05 \\
ConAnnotate~\cite{10.1145/3696461} & Annotation-based & 75.32$\pm$1.24 & 74.41$\pm$1.31 & 76.98$\pm$1.08 & 76.32$\pm$1.15 & 77.12$\pm$0.98 & 76.23$\pm$1.07 \\
\textit{AutoLabel} (ours) & Annotation-based & \textbf{96.09$\pm$0.37} & \textbf{96.15$\pm$0.42} & 97.48$\pm$0.31 & \textbf{97.76$\pm$0.28} & 97.23$\pm$0.35 & 97.28$\pm$0.39 \\
\hline
\end{tabular}}
\end{table}

\begin{table}[t]
\centering
\caption{Per-class F1 (\%, mean $\pm$ std over five seeds) on the test recordings.}
\label{tab:classwise}
\resizebox{\textwidth}{!}{%
\begin{tabular}{@{}lccccccccc@{}}
\hline
 & \multicolumn{3}{c}{NGSIM US-101}
 & \multicolumn{3}{c}{UAH-DriveSet}
 & \multicolumn{3}{c}{In-house} \\
Method & \texttt{low} & \texttt{moderate} & \texttt{high}
 & \texttt{low} & \texttt{moderate} & \texttt{high}
 & \texttt{low} & \texttt{moderate} & \texttt{high} \\
\hline
TS-TFC
& 75.13$\pm$1.10 & 79.86$\pm$0.85 & 83.24$\pm$0.78
& 94.73$\pm$0.42 & 96.08$\pm$0.38 & 96.44$\pm$0.36
& 92.47$\pm$0.61 & 94.82$\pm$0.48 & 96.09$\pm$0.43 \\

TimesURL
& 94.76$\pm$0.48 & 96.13$\pm$0.35 & 95.97$\pm$0.31
& 96.83$\pm$0.30 & 98.02$\pm$0.24 & 97.89$\pm$0.22
& 97.53$\pm$0.25 & 98.61$\pm$0.20 & 98.46$\pm$0.19 \\

TS2Vec
& 92.83$\pm$0.62 & 95.17$\pm$0.45 & 95.74$\pm$0.40
& 95.23$\pm$0.46 & 96.47$\pm$0.39 & 97.20$\pm$0.34
& 95.83$\pm$0.42 & 97.38$\pm$0.35 & 97.83$\pm$0.32 \\

MHCCL
& 91.47$\pm$0.85 & 94.83$\pm$0.62 & 95.37$\pm$0.55
& 84.53$\pm$0.98 & 89.17$\pm$0.81 & 90.69$\pm$0.76
& 83.47$\pm$1.15 & 89.03$\pm$0.94 & 91.47$\pm$0.87 \\

ConAnnotate
& 69.13$\pm$1.35 & 75.47$\pm$1.12 & 78.64$\pm$1.05
& 71.53$\pm$1.21 & 77.17$\pm$1.08 & 80.26$\pm$0.95
& 71.07$\pm$1.18 & 76.93$\pm$0.96 & 80.69$\pm$0.88 \\

AutoLabel (ours)
& 94.83$\pm$0.43 & 96.47$\pm$0.36 & 97.15$\pm$0.31
& 96.83$\pm$0.35 & 98.13$\pm$0.27 & 98.38$\pm$0.24
& 96.03$\pm$0.40 & 97.77$\pm$0.32 & 98.04$\pm$0.29 \\
\hline
\end{tabular}}
\end{table}

\subsection{End-to-End Wall-Clock Time}
\label{sec:efficiency}

\begin{table}[t]
\centering
\caption{Time required to annotate one hour of driving data. Human effort is in person-hours; computation is wall-clock time on the hardware of Section~\ref{sec:setup}.}
\label{tab:runtime_comparison}
\resizebox{0.95\textwidth}{!}{%
\begin{tabular}{p{3.2cm} p{3.2cm} p{8cm} p{3.5cm}}
\hline
\textbf{Method} & \textbf{Type} & \textbf{Computation / Human Effort} & \textbf{Total Time} \\
\hline
Manual annotation & Human experts
& $\approx$6--7~h per annotator $\times$ 3 annotators \newline
+ consensus verification
& $\approx$18--21~h \\
TS2Vec / TimesURL & Label-efficient
& $\approx$2--3~h GPU training \newline
+ manually labeled windows for semantic mapping
& $\approx$2--3~h + manual labeling \\
ConAnnotate & Annotation-based
& $\approx$2--3~h GPU training \newline
+ $\approx$1.45~h LLM inference \newline
+ manually labeled prototypes
& $\approx$3.5--4.5~h + manual labeling \\
\textit{AutoLabel} (ours) & Annotation-based
& Stage~1: $\approx$25~min \newline
(data loading, training, clustering, smoothing) \newline
Stage~2: $\approx$1.45~h LLM semantic labeling ($R = 200$ calls)
& $\approx$1~h~52~min \\
\hline
\end{tabular}}
\end{table}

Table~\ref{tab:runtime_comparison} compares the end-to-end time requirements of different approaches for processing a one-hour driving log. Manual annotation requires approximately 18--21 person-hours when accounting for three independent annotators and consensus verification. Label-efficient methods such as TS2Vec and TimesURL require approximately 2--3~h of GPU training, and they need labeled data to map the learned representations to semantic labels. ConAnnotate incurs an additional LLM inference cost of approximately 1.45~h following model training, bringing its total processing time to approximately 3.5--4.5~h. In comparison, \textit{AutoLabel} completes its representation learning, clustering, and temporal smoothing stages in approximately 25~min, followed by 1.45~h of LLM-based semantic labeling, resulting in a total processing time of approximately 1~h~52~min. Unlike manual annotation and approaches requiring human-provided semantic supervision, \textit{AutoLabel} generates semantic labels and associated confidence scores without instance-level manual annotation. Furthermore, the time required for semantic labeling is determined primarily by the number of LLM calls ($R = 200$) rather than by the duration of the driving log, which makes the overall annotation cost increasingly favorable as the volume of processed driving data grows.

\subsection{Design Choices}
\label{sec:design}

\begin{table}[t]
\centering
\caption{Encoder comparison on NGSIM US-101: final reconstruction and cosine losses, the training objective $\alpha\,\mathcal{L}_{\mathrm{recon}} + \beta\,\mathcal{L}_{\mathrm{cos}}$ ($\alpha = 1$, $\beta = 0.3$), and the silhouette score of the $K$-Means solution.}
\label{tab:encoder_selection}
\resizebox{0.60\textwidth}{!}{%
\begin{tabular}{@{}lcccc@{}}
\hline
\textbf{Encoder} & \textbf{Recon $\downarrow$} & \textbf{Cosine $\downarrow$} & \textbf{Objective $\downarrow$} & \textbf{Silhouette $\uparrow$} \\
\hline
CNN            & 0.049 & 0.045 & 0.062 & 0.30 \\
LSTM           & 0.087 & 0.073 & 0.109 & 0.26 \\
BiLSTM         & 0.045 & 0.042 & 0.058 & 0.27 \\
CNN + LSTM     & 0.044 & 0.041 & 0.056 & 0.34 \\
CNN + BiLSTM   & \textbf{0.039} & \textbf{0.038} & \textbf{0.050} & \textbf{0.38} \\
\hline
\end{tabular}}
\end{table}

\begin{table}[t]
\centering
\caption{Label-free clustering quality on NGSIM US-101 for different numbers of clusters $K$.}
\label{tab:cluster_sensitivity}
\resizebox{0.80\linewidth}{!}{%
\begin{tabular}{@{}lccccc@{}}
\hline
 & $K=2$ & $K=3$ & $K=4$ & $K=5$ & $K=6$ \\
\hline
Silhouette score $\uparrow$ & 0.31 & \textbf{0.38} & 0.25 & 0.21 & 0.23 \\
Davies--Bouldin index $\downarrow$ & 1.28 & \textbf{0.92} & 1.47 & 1.74 & 1.61 \\
\hline
\end{tabular}}
\end{table}

\begin{table}[t]
\centering
\caption{Language models on NGSIM US-101, with the same prompt, temperature 0, and $R = 200$.}
\label{tab:llm_comparison}
\resizebox{0.70\linewidth}{!}{%
\begin{tabular}{@{}lcccc@{}}
\hline
 & Phi-4 (14B) & Llama 3.2 (3B) & Mistral (7B) & TinyLlama (1.1B) \\
\hline
Accuracy (\%) & 93.10 & \textbf{96.09} & 89.31 & 74.70 \\
Macro-F1 (\%) & 92.67 & \textbf{96.15} & 89.70 & 73.90 \\
\hline
\end{tabular}}
\end{table}

\paragraph{Encoder Selection}
Table~\ref{tab:encoder_selection} compares five encoders by their reconstruction and cosine losses, the weighted training objective, and the silhouette score of the resulting clusters. Hybrid convolutional-recurrent encoders outperform recurrent-only ones on both criteria, suggesting that convolutions capture local temporal patterns that complement sequential modeling. CNN+BiLSTM achieves the lowest training objective (0.050) and the highest silhouette score (0.38), and is used as the default encoder.

\paragraph{Clustering Configuration}
We use $K$-Means because it minimizes the within-cluster squared-distance term in our objective, and its hard assignments give each window a single cluster, as required by the mapping of clusters to aggressiveness categories. Gaussian mixture models were sensitive to initialization and produced overlapping assignments, and DBSCAN was sensitive to its density parameters and frequently produced small clusters; both yielded less stable semantic categories. The number of clusters is fixed by the taxonomy, $K = |\mathcal{C}| = 3$. This choice is consistent with the structure of the embedding space: among $K \in \{2, \dots, 6\}$, $K = 3$ achieves the highest silhouette score (0.38) and the lowest Davies--Bouldin index (0.92) (Table~\ref{tab:cluster_sensitivity}).

\paragraph{Language Model Selection}
Table~\ref{tab:llm_comparison} compares four locally deployed open-source language models with the same prompt, temperature 0, and $R = 200$. Llama 3.2 (3B) yields the highest agreement confidence (81.16\%; Fig.~\ref{fig:rounds}), a label-free criterion, and is therefore selected; it also achieves the highest accuracy (96.09\%) and macro-F1 (96.15\%). The larger Phi-4 (14B) and Mistral (7B) perform worse, showing that parameter count alone does not determine annotation quality, whereas TinyLlama (1.1B) falls well behind on both metrics. Llama 3.2 is also the smallest of the three strongest models and the least expensive to run.

\subsection{Learning stage analysis}

\begin{figure}[t]
    \centering
    \begin{subfigure}[b]{0.48\textwidth}
        \centering
        \includegraphics[width=\linewidth]{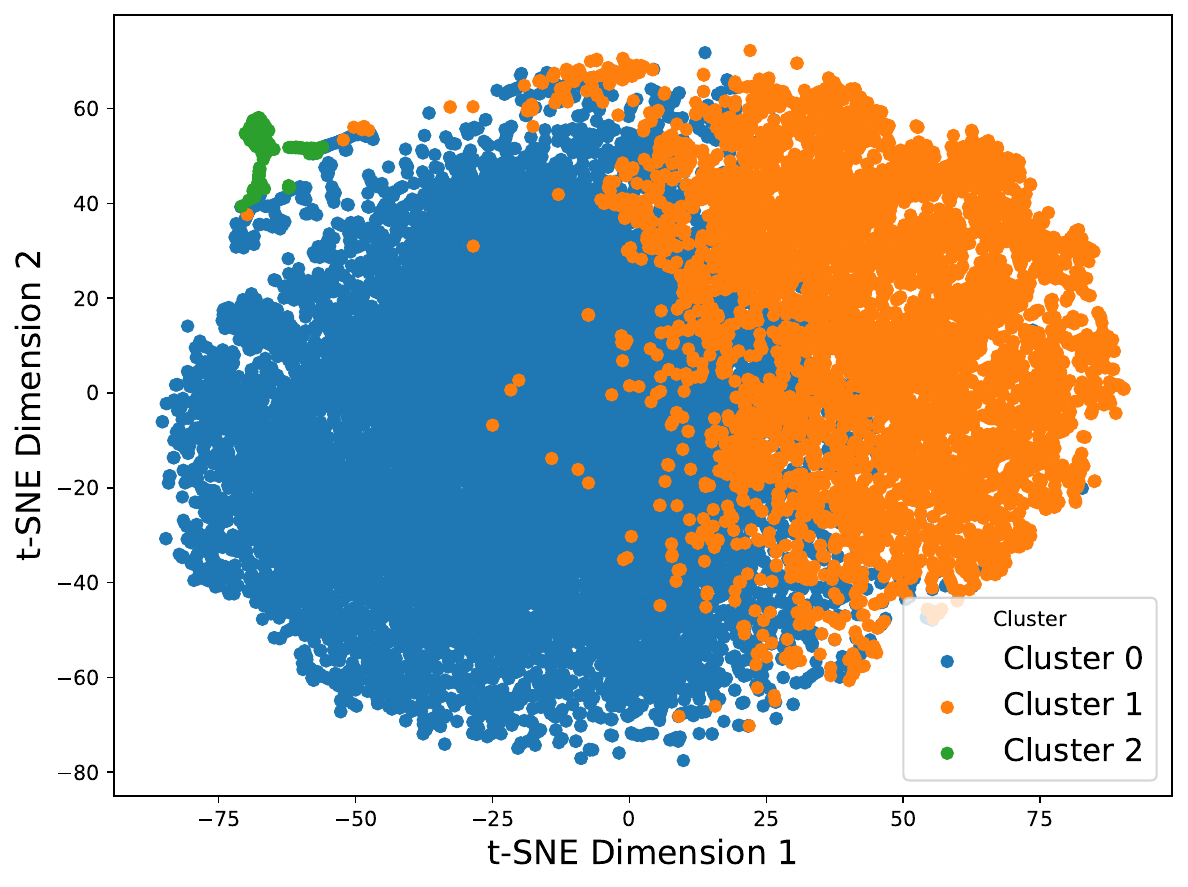}
        \caption{}
        \label{fig:raw}
    \end{subfigure}
    \hfill
    \begin{subfigure}[b]{0.48\textwidth}
        \centering
        \includegraphics[width=\linewidth]{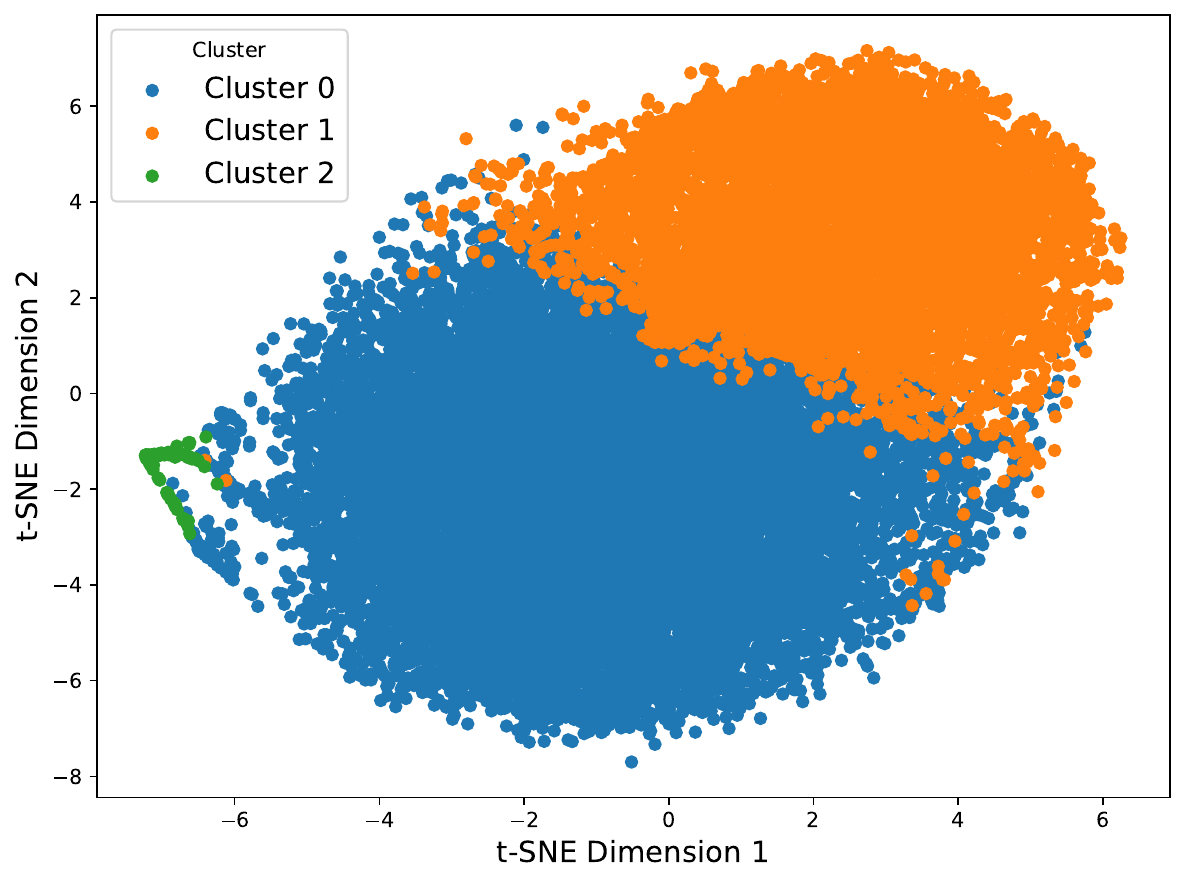}
        \caption{}
        \label{fig:smoothed}
    \end{subfigure}
    \caption{t-SNE projection of the Stage~1 embeddings on NGSIM US-101, colored by cluster assignment (a)~before and (b)~after temporal smoothing.}
\label{fig:tsne}
    \label{fig:embeddings}
\end{figure}

\begin{figure}[!t]
    \centering
    \begin{subfigure}[b]{0.47\linewidth}
        \centering
        \includegraphics[width=\linewidth]{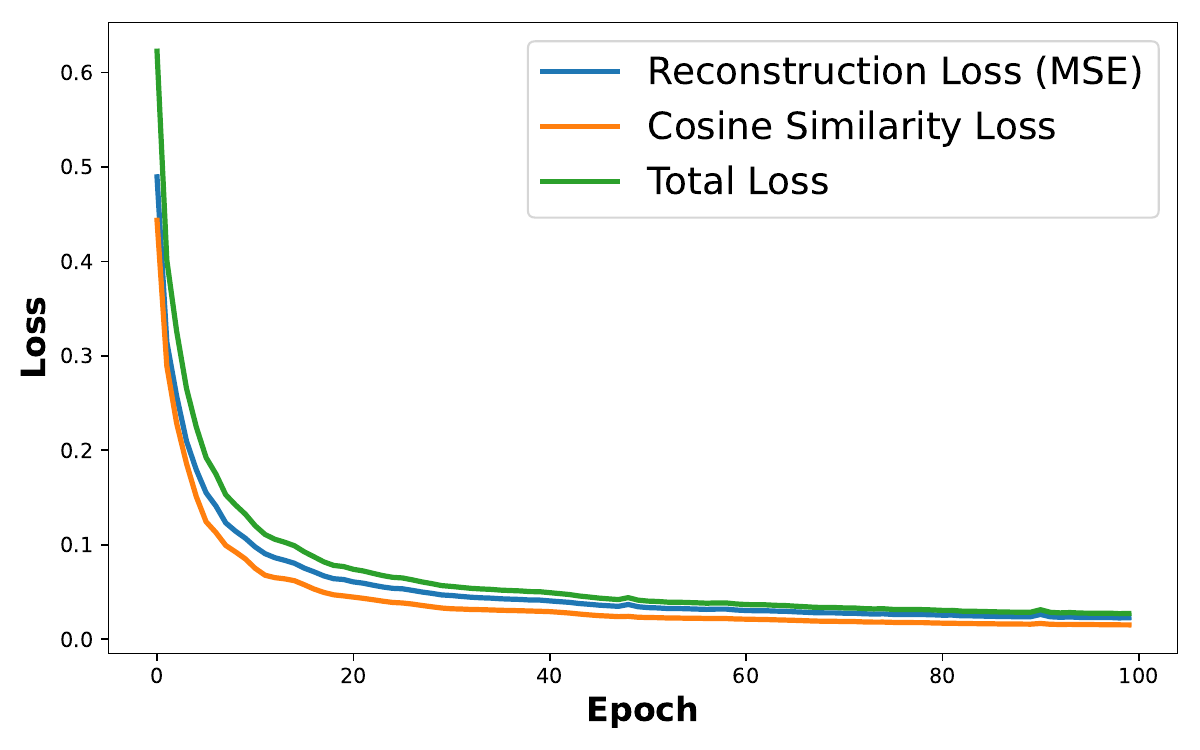}
        \caption{}
        \label{fig:training}
    \end{subfigure}
    \hfill
    \begin{subfigure}[b]{0.49\linewidth}
        \centering
        \includegraphics[width=\linewidth]{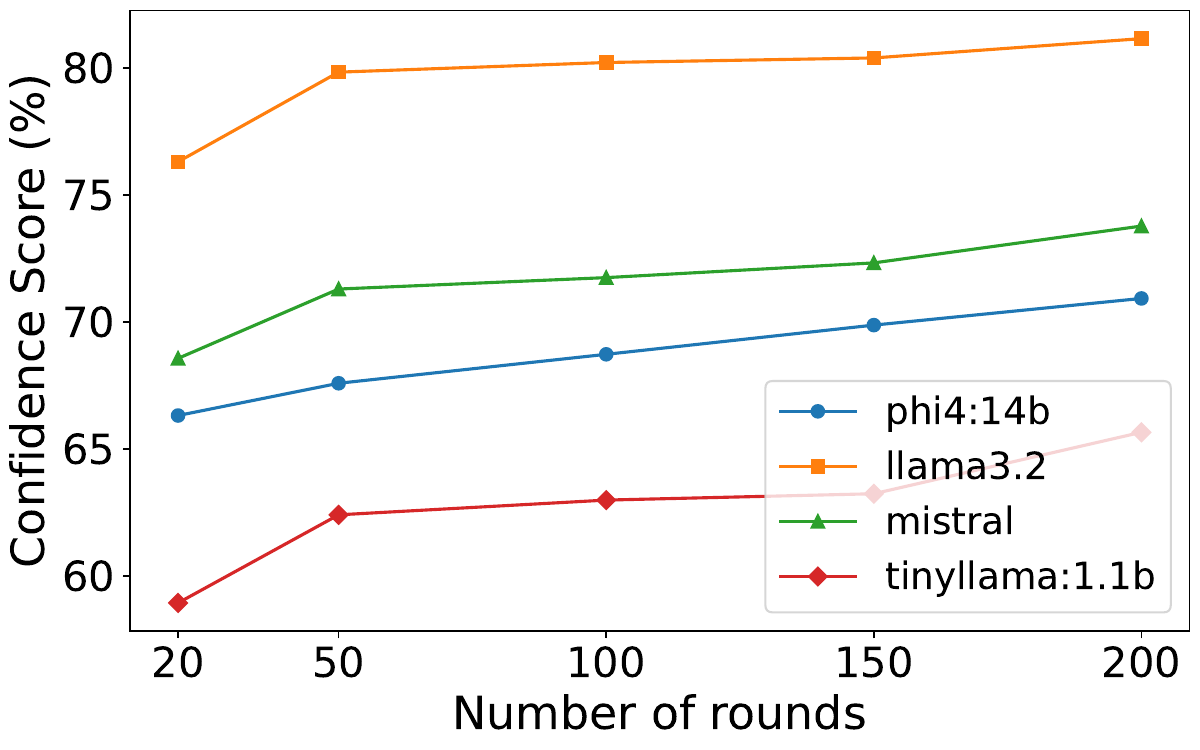}
        \caption{}
        \label{fig:rounds}
    \end{subfigure}
    \caption{(a) Reconstruction loss, cosine loss, and training objective over 100 epochs on NGSIM US-101. (b) Agreement confidence (mean over the three clusters) of each language model on NGSIM US-101 as a function of the number of valid rounds $R$; each point is computed from a separate run with $R$ valid rounds.}
    \label{fig:combined}
\end{figure}

\begin{table}[t]
\centering
\caption{Component ablation: macro-F1 (\%) and agreement confidence $\mathrm{Conf}$ (\%).}
\label{tab:ablation}
\resizebox{0.8\textwidth}{!}{%
\begin{tabular}{@{}lcccccc@{}}
\hline
 & \multicolumn{2}{c}{NGSIM US-101} & \multicolumn{2}{c}{UAH-DriveSet} & \multicolumn{2}{c}{In-house} \\
Variant & Macro-F1 & Conf & Macro-F1 & Conf & Macro-F1 & Conf \\
\hline
\textit{AutoLabel} & 96.15 & 81.16 & 97.76 & 83.42 & 97.28 & 82.67 \\
w/o encoding & 49.27 & 55.87 & 52.84 & 57.36 & 50.91 & 56.42 \\
w/o cosine term ($\beta = 0$) & 88.42 & 77.35 & 90.16 & 78.82 & 89.37 & 78.14 \\
w/o clustering & 69.20 & 67.85 & 72.48 & 69.12 & 70.36 & 68.47 \\
w/o temporal smoothing ($\lambda = 0$) & 85.97 & 74.20 & 87.63 & 75.81 & 86.84 & 75.12 \\
w/o statistical descriptors & 25.34 & 52.87 & 28.71 & 58.90 & 26.92 & 60.96 \\
\hline
\end{tabular}}
\end{table}

\begin{table}[t]
\centering
\caption{Knowledge ablation on the same Stage~1 clusters: macro-F1 (\%) and agreement confidence $\mathrm{Conf}$ (\%).}
\label{tab:kb}
\resizebox{0.8\textwidth}{!}{%
\begin{tabular}{@{}lcccccc@{}}
\hline
 & \multicolumn{2}{c}{NGSIM US-101} & \multicolumn{2}{c}{UAH-DriveSet} & \multicolumn{2}{c}{In-house} \\
Mapping & Macro-F1 & Conf & Macro-F1 & Conf & Macro-F1 & Conf \\
\hline
Random mapping (expected) & 35.83 & -- & 34.49 & -- & 34.42 & -- \\
Rule-only (no LLM) & 86.32 & -- & 88.14 & -- & 87.26 & -- \\
\hline
LLM, w/o pre-defined classes & 19.30 & 19.86 & 21.47 & 22.15 & 20.38 & 21.06 \\
LLM, w/o all rules & 81.40 & 76.30 & 83.62 & 77.84 & 82.51 & 77.12 \\
LLM, w/o rule (1): acceleration & 92.18 & 79.24 & 93.74 & 80.65 & 92.86 & 80.12 \\
LLM, w/o rule (2): headway & 90.76 & 78.16 & 92.38 & 79.54 & 91.47 & 78.83 \\
LLM, w/o rule (3): velocity & 91.43 & 78.72 & 93.05 & 80.08 & 92.14 & 79.36 \\
\textit{AutoLabel} (all rules) & 96.15 & 81.16 & 97.76 & 83.42 & 97.28 & 82.67 \\
\hline
\end{tabular}}
\end{table}

Figure~\ref{fig:tsne} shows a t-SNE projection of the Stage~1 embeddings on NGSIM US-101, colored by cluster assignment before and after temporal smoothing. Before smoothing, many windows near cluster boundaries are assigned to a different cluster than their temporal neighbors, causing neighboring regions to overlap in color. After smoothing, these windows are reassigned to the cluster of their neighbors, and each region is colored more consistently. Figure~\ref{fig:training} shows the reconstruction loss, the cosine loss, and the training objective over 100 epochs. All three decrease steadily and converge within about 40 epochs. The decline of the cosine loss shows that the embeddings of adjacent windows become increasingly similar, as the cosine term intends.

\section{Ablation Study}

\paragraph{Component Ablation}
Table~\ref{tab:ablation} removes one component at a time while retaining the rest of the pipeline. In \emph{w/o encoding}, $K$-Means is applied to the flattened, standardized windows instead of the embeddings; in \emph{w/o cosine term}, the encoder is trained with the reconstruction loss only ($\beta = 0$); in \emph{w/o clustering}, the LLM labels each sampled window on its own, without comparison with the other clusters; in \emph{w/o temporal smoothing}, the initial assignments are used as final ($\lambda = 0$); and in \emph{w/o statistical descriptors}, the LLM receives the 64-dimensional embeddings instead of the descriptors. Removing the descriptors causes the greatest degradation, reducing macro-F1 to 25.34--28.71\%, indicating that learned representations must be translated into interpretable statistics before they are presented to the LLM. Agreement confidence nevertheless remains between 52.87\% and 60.96\%, showing that consistent responses do not guarantee semantically correct ones. Removing the encoder lowers macro-F1 to approximately 49--53\%, indicating that standardized raw windows are not sufficiently discriminative for clustering. Removing clustering reduces macro-F1 to 69.20--72.48\%, suggesting that comparing aggregated behavioral patterns provides context that labeling windows independently lacks. Temporal smoothing adds about 10 percentage points by suppressing inconsistent assignments across adjacent windows, and the cosine term adds approximately 7--8 points by preserving consistency between neighboring windows in the learned representations. These trends hold across all three datasets, supporting the complementary contributions of representation learning, clustering, descriptor extraction, and temporal smoothing.

\paragraph{Knowledge Base and Semantic Labeling}
Table~\ref{tab:kb} isolates the contribution of domain knowledge and LLM-based semantic mapping, keeping the Stage~1 clusters unchanged across all configurations. A random one-to-one mapping of clusters to categories achieves 34.42--35.83\% macro-F1, which is at the chance level. Applying the three-domain rules directly to the cluster descriptors yields 86.32--88.14\%, indicating that the knowledge base captures substantial behavioral information. For this rule-only mapping, clusters are ranked by median acceleration variability and spike count (rule 1) and by median headway (rule 2); the two ranks are summed, with mean velocity breaking ties (rule 3), and the clusters are assigned \texttt{high}, \texttt{moderate}, and \texttt{low} in rank order. The LLM without domain rules performs worse (81.40--83.62\%), confirming that it benefits substantially from explicit domain constraints. Combining the LLM with all three rules raises macro-F1 to 96.15--97.76\%, about 10 percentage points above the rule-only mapping, indicating that the LLM integrates multiple descriptor characteristics with domain knowledge more effectively than a fixed ranking does. Removing the acceleration, headway, and velocity rules reduces macro-F1 by approximately 4.0--4.4, 5.4--5.8, and 4.7--5.1 points, respectively; the headway rule has the greatest impact across all datasets, suggesting that relative vehicle spacing is particularly important for distinguishing driving behaviors. Removing the predefined taxonomy yields the weakest LLM configuration, with macro-F1 of 19.30--21.47\%: the LLM generates open-ended descriptions (e.g., \textit{safe}, \textit{tailgating}, \textit{assertive}) that do not necessarily match the target categories and are counted as incorrect, and agreement confidence falls to 19.86--22.15\%, reflecting the variability of the generated labels. Overall, the rules guide the interpretation of the descriptors, while the taxonomy keeps the labels consistent with the target label space.

%% file: Conclusion_and_Future_Work.tex
\section{Conclusion}
We presented \textit{AutoLabel}, a knowledge-guided framework that assigns semantic behavior labels to naturalistic driving data without instance-level annotation. It discovers recurring behaviors through temporally consistent representation learning, clustering, and temporal smoothing, and grounds each in an expert taxonomy by prompting an LLM with its statistical descriptors and a small set of expert rules, yielding a label for every time step and an agreement confidence for each behavior. On three datasets, \textit{AutoLabel} outperforms the closest annotation-based method by more than 20 points in macro-F1 and performs comparably to label-efficient methods that require labeled windows. The ablations show that expert knowledge is central: the rules alone recover most of the semantic structure, the LLM adds about 10 points, and removing the rules or the taxonomy sharply degrades the labels. The framework is currently limited to a coarse three-level taxonomy, rules for longitudinal behavior only, and video-based headway for smartphone data. Future work will extend it to finer taxonomies and lateral maneuvers such as lane changes, and reduce its reliance on a fixed taxonomy without sacrificing semantic consistency.

\section*{Declaration of generative AI and AI-assisted technologies in the writing process}
During the preparation of this work, the authors used Claude to improve the manuscript's language, readability, and conciseness. After using this tool, the authors reviewed and edited the content as needed and take full responsibility for the published article.
